\documentclass[letterpaper]{article} %
\usepackage{aaai2027} %
\usepackage[hyphens]{url} %
\usepackage{graphicx} %
\usepackage{natbib} %
\usepackage{caption} %
\usepackage{algorithm}
\usepackage{algorithmic}

\usepackage{newfloat}
\usepackage{listings}
\DeclareCaptionStyle{ruled}{labelfont=normalfont,labelsep=colon,strut=off} %
\floatstyle{ruled}
\newfloat{listing}{tb}{lst}{}
\floatname{listing}{Prompt}

\usepackage{booktabs}

\usepackage{amsmath}
\usepackage{amssymb}

\definecolor{qpurple}{RGB}{128,0,160}
\definecolor{qgreen}{RGB}{0,140,60}
\definecolor{qred}{RGB}{210,30,30}
\definecolor{qyellow}{RGB}{190,145,0}
\definecolor{qgrey}{RGB}{110,110,110}
\definecolor{qorange}{RGB}{230,120,0}
\definecolor{qblue}{RGB}{30,90,230}

\title{WordPin: Putting Words Back on the Page for VLM-Based Document OCR}

\author{
    Jaeyeon Kang\textsuperscript{\rm 1},
    Kibeom Hong\textsuperscript{\rm 2,\rm 3}\corresponding
}
\affiliations{
    \textsuperscript{\rm 1}CCK Solution Inc.\\
    \textsuperscript{\rm 2}Sookmyung Women's University\\
    \textsuperscript{\rm 3}ICT Convergence Research Institute\\
    jykang@ccksolution.com, kb.hong@sookmyung.ac.kr
}

\begin{document}

\maketitle

\begin{abstract}
VLM-based OCR systems transcribe documents into clean, layout-aware text, but the resulting transcript is unanchored, as word locations are discarded during generation. Many uses of a transcript, including verification, redaction, and evidence highlighting, require the position of every word on the page. We formulate the recovery of these positions as \textbf{text-as-query grounding}, in which each transcript word serves as a query that localizes its own box. The central difficulty of this formulation is repetition, as a document repeats many words and identical words share both their text and their glyphs, so their scores are nearly tied. We present \textbf{WordPin}, a single VLM-agnostic model that grounds a whole page in one forward pass and breaks these ties by exploiting each word's surrounding context at three widening scopes. Local context lets each query absorb its transcript neighbors, a page-adjacency walk (PAW) propagates placements between neighboring words along a learned reading-order map, and a training-free adjacency-guided assignment (AGA) settles each remaining duplicate by preferring one-to-one assignments in which consecutive words land on adjacent boxes. Across five document domains, WordPin attains 98.2\% word accuracy, remains within half a point of that on repeated words, and grounds a page $320\times$ faster than prompting the VLM directly.
\end{abstract}
\section{Introduction}
\label{sec:intro}
\begin{figure}[t]
  \centering
  \includegraphics[width=\columnwidth]{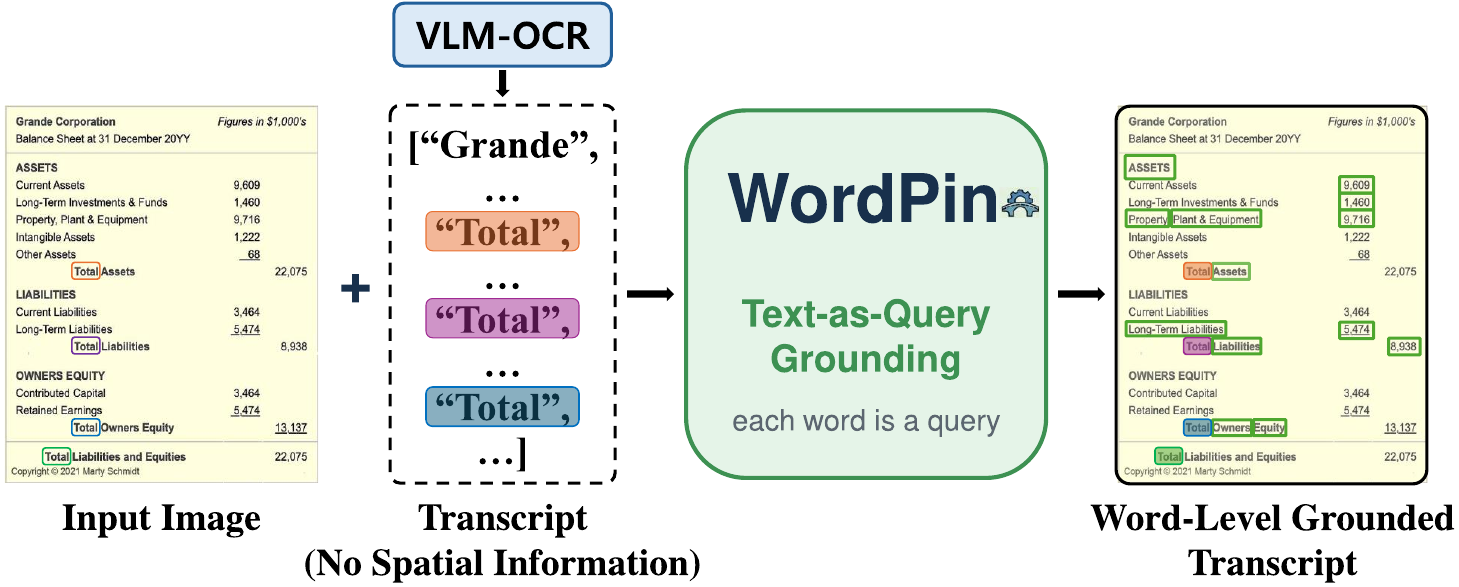}
  \caption{From words back to pixels. VLM-OCR produces an accurate
  transcript but discards word coordinates. Without modifying the VLM, WordPin
  uses each transcript word as a query to recover its location on the page,
  including the distinct locations of repeated words such as ``Total''.}
  \label{fig:teaser}
\end{figure}

VLM-based OCR systems (VLM-OCR) have become the leading approach to reading
documents. Such a system transcribes a page image into a
complete, reading-ordered transcript robust to varied fonts,
degradation, and complex layouts. Because it treats OCR as text generation, the
transcript records what the page contains but not where each word lies. Yet
many applications require those locations, whether to verify an
amount against the pixels of a receipt, redact a name in a contract, or
highlight the evidence behind a retrieved answer. Recovering them means
placing every word back on the page from the image and transcript alone (Figure~\ref{fig:teaser}).

The obvious remedy is to ask the VLM itself for coordinates, and several
systems do, but mostly at block or line granularity or for one query string at a time.
PaddleOCR-VL~\cite{cui2025paddleocrvl} ties text to its source region at the
layout level, and general-purpose VLMs ground salient objects rather than every
word. Forcing word-level boxes from the VLM raises three problems. First, a page
carries hundreds to thousands of words, so generating coordinates for all of
them autoregressively inflates output length, memory, and latency. Second,
reliable coordinate output should be trained in, and fine-tuning a VLM for
grounding demands substantial memory and time that recur with every new
backbone. Third, even when coordinates are forced through prompting, they
remain unreliable. Frontier VLMs transcribe a page far more accurately than
they localize it (\S\ref{sec:experiments}), and a benchmark built for this
task reaches the same conclusion~\cite{li2025trig}.

An alternative leaves the VLM unchanged and adds a separate text spotter,
aligning its boxes to the transcript by string matching. The alignment holds
only when the two sides agree on text, on units, and on order, and a page
offers no such guarantee. Either system may misread, so the same word can
appear as two different strings. A spotter
delimits text by visual extent rather than by word, so a box need not
correspond to exactly one transcript word. Reading order departs from
the top-to-bottom, left-to-right convention wherever columns, tables, and
forms appear, so boxes cannot be sequenced geometrically to recover the
transcript order.
Both approaches attach localization to a model built for another
purpose: a VLM-OCR asked for text rather than geometry, or a spotter asked for
boxes rather than a transcript.

Repetition persists even where both approaches succeed.
Documents reuse words frequently, from a ``Total'' repeated down a receipt
(Figure~\ref{fig:teaser}) to a name recurring throughout a contract. Every
occurrence renders identically, so appearance alone cannot distinguish them.
Telling them apart therefore requires deciding a page's words jointly rather
than one at a time. To ground a transcript under this ambiguity without retrofitting
the VLM, we propose \textbf{WordPin}, a single VLM-agnostic model trained
once and reused across backbones. WordPin casts the task as \textbf{text-as-query
grounding}, encoding each transcript word as a query, scoring it against the
candidate boxes of the page, and selecting the highest-scoring box as its
location.

Because a query is built from a word's text, repeated occurrences produce
identical queries. Yet their surroundings differ even when their text is the
same, and WordPin exploits that difference at three widening scopes. At the
query level, local context lets each word attend to its reading-order
neighbors, so occurrences with different neighbors form distinct queries. At
the score level, a page-adjacency walk (PAW) infers the order in which boxes
are read and propagates the placement of confident words to adjacent ones. At
the assignment level, a training-free adjacency-guided assignment (AGA) matches
words to boxes one-to-one, and PAW's order settles each remaining duplicate on
the box that continues the order.
Each adds what the others lack: transcript neighbors, page order, exclusivity.

No existing dataset pairs a reading-ordered transcript with per-word boxes,
so we construct a five-domain benchmark with manually verified word
locations, on which nearly half of all words repeat. Across it,
WordPin attains 98.2\% word accuracy and remains within half a point of that on
repeated words, runs roughly 320$\times$ faster than prompting the VLM for boxes, and transfers without retraining to transcripts from VLM-OCR models
unseen in training. These results show that grounding can come from a single
external model, independent of the VLM-OCR backend that writes the transcript.
\section{Related Work}
\label{sec:related}

\paragraph{VLM-based document OCR.}
Proprietary VLMs demonstrated that a single autoregressive model can transcribe complex documents beyond the accuracy of traditional detect-then-recognize pipelines~\cite{gemini2023,openai2023gpt4v}, and open-source VLMs have since closed much of the gap~\cite{poznanski2025olmocr,cui2025paddleocrvl,dong2026qianfan,duan2026glmocr}. 
We regard them as the source of our input rather than as baselines, and recover the word locations that generation omits.
 
\paragraph{Grounding inside the VLM.}
One line of work fine-tunes the VLM to emit coordinates together with text, from discretized location tokens to instruction-tuned grounded OCR and location-primed generation~\cite{peng2023kosmos2,lv2023kosmos25,wang2023tgdoc,hu2024docowl15,zhou2025dogr,gutenocr2026,sun2024locr}. Most emit lines or blocks; DocOwl~1.5 and DOGR also return word boxes, but for one query string at a time, so the repeated occurrences of a word receive the same query. The benchmark TRIG~\cite{li2025trig} finds that current VLMs still fall short of reliable text grounding, and such fine-tuning recurs for every backbone while risking the transcription quality for which the VLM is used~\cite{kirkpatrick2017overcoming}. WordPin instead keeps the VLM unchanged and remains backbone-agnostic.

\paragraph{End-to-end text spotting.}
Text spotters jointly detect and recognize text, whether as Transformer decoders with shared queries~\cite{huang2022swintextspotter,ye2023deepsolo,huang2023estextspotter,qiao2024dntextspotter} or as sequence generators~\cite{liu2023sptsv2,kil2023units}. Their boxes can be aligned to a transcript by string matching, but the alignment inherits the spotter's recognition errors, disagrees on the unit of detection, and struggles to separate repeated words. WordPin instead grounds each word directly, without an alignment stage.
 
\begin{figure*}[t]
  \centering
  \includegraphics[width=0.95\textwidth]{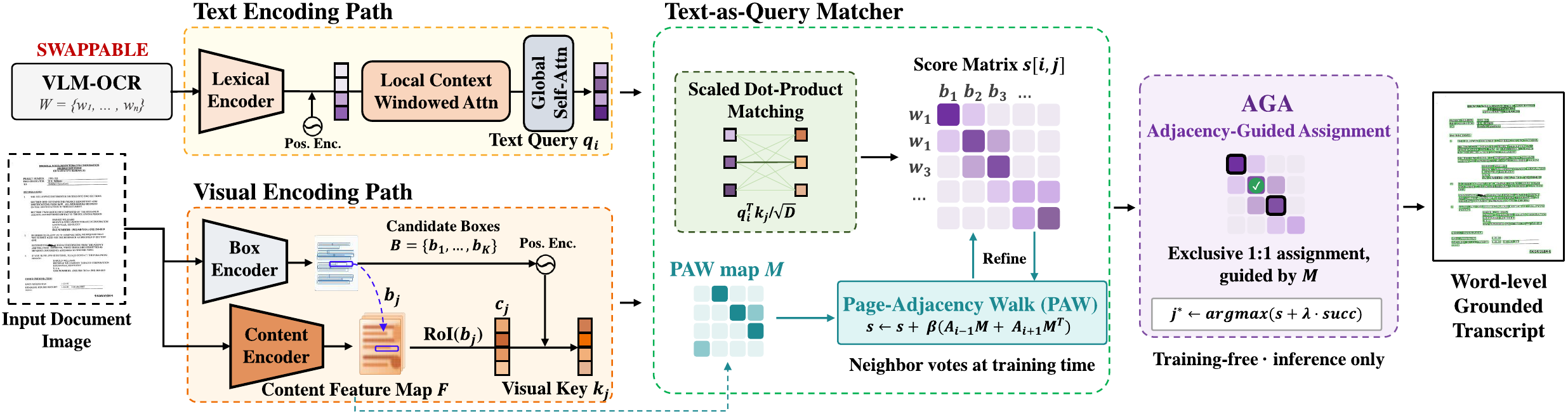}
  \caption{WordPin overview. 
  With the VLM-OCR untouched, the text path turns every
  word of the VLM-OCR transcript into a query, the visual path turns
  the page into candidate boxes carrying visual keys, and the matcher scores
  every query against every key. PAW adds neighbor votes to the score matrix
  along the page-adjacency map $M$, read off the page and learned with the
  model, and AGA then resolves the one-to-one assignment training-free at
  inference.
  }
  \label{fig:overview}
\end{figure*}

\paragraph{Word spotting.}
Query-by-string word spotting is the closest precedent to our formulation. From a single query string, these methods retrieve and rank the image regions depicting it, returning multiple equally valid regions when the string repeats~\cite{almazan2014word,sudholt2016phocnet,wilkinson2016semantic,wilkinson2017neural,zhao2020query}, and the setting has remained centered on handwritten archives~\cite{retsinas2023kws,papazis2025rerank}. WordPin instead conditions on the full transcript and grounds every word to a distinct box, separating repeated strings by their position in the transcript and their surroundings on the page.

\section{Method}
\label{sec:method}

We cast word grounding as text-as-query grounding, in which each transcript word acts as the query that localizes its own box. Let $I$ be a document image and $W = (w_1, \dots, w_N)$ the reading-ordered word sequence parsed from a VLM-OCR transcript. For each word $w_i$, WordPin predicts an axis-aligned box $\hat b_i$ and a presence probability $\hat p_i \in [0,1]$ that $w_i$ appears on the page,
\begin{equation}
f(I, W) = \{(\hat b_i, \hat p_i)\}_{i=1}^{N}.
\end{equation}
Each word on the page occupies its own box, and a hallucinated word, absent from the page, is rejected through $\hat p_i$.
\subsection{Architecture}
\label{sec:base}
WordPin comprises a text encoding path, a visual encoding path, and a matcher
(Figure~\ref{fig:overview}). The text path encodes each transcript word $w_i$
into a query $q_i$, the visual path encodes the page into $K$ candidate boxes
$\{b_j\}$ with visual keys $\{k_j\}$, and the matcher assigns each query to a
candidate by scoring all query-key pairs.

\paragraph{Text encoding path.}
A lexical encoder
maps each word from its characters into an embedding $E_i$. Localization
requires the word's surface form rather than its semantic meaning, so ``1''
and ``one'' remain far apart while two occurrences of ``Total''
(Figure~\ref{fig:teaser}) initially receive identical embeddings. A learned projection and a reading-order
positional encoding form the query
\begin{equation}
q_i = \mathrm{proj}(E_i) + \mathrm{PE}(i).
\end{equation}
Before visual matching, these queries pass through local contextualization
(\S\ref{sec:duplicates}) followed by global self-attention.

\paragraph{Visual encoding path.}
The visual path represents each candidate by its location and its content. A
DETR-style box encoder~\cite{carion2020detr} proposes $K$ candidate boxes
$\{b_j\}_{j=1}^{K}$ with objectness scores, over which all matching is
performed. In parallel, a content encoder produces a content feature map $F$,
and RoIAlign~\cite{he2017maskrcnn} within each box $b_j$ yields a content
feature $c_j$ describing the glyphs it contains. The visual key combines
content and location,
\begin{equation}
k_j \;=\; c_j \;+\; \mathrm{PE}_{\mathrm{box}}(b_j),
\end{equation}
where $\mathrm{PE}_{\mathrm{box}}$ encodes the box coordinates, separately
from the reading-order encoding $\mathrm{PE}$ of the text path. Location and content are encoded separately, the former indicating
that text is present and the latter what it is. We provide the implementation
details of both paths in the appendix.

\paragraph{Matching and outputs.}
The two paths meet in the matcher, which scores every textual query against
every visual key and normalizes each word's row into a belief over candidates,
\begin{equation}
s[i,j] \;=\; \frac{\langle q_i, k_j \rangle}{\sqrt{D}},
\qquad
A_i \;=\; \mathrm{softmax}_j\, s[i,\cdot],
\end{equation}
with $D$ the embedding dimension. The predicted box is the belief-weighted
combination
\begin{equation}
\hat b_i \;=\; \textstyle\sum_j A_i[j]\, b_j,
\end{equation}
which is soft during training so box-regression losses propagate into
$s$, and becomes the argmax candidate at inference. The same belief pools
the content, $\hat c_i = \sum_j A_i[j]\, c_j$. A presence head predicts
$\hat p_i$ from $q_i$, $\hat c_i$, and summary statistics of the row
$s[i,\cdot]$. A word the page does not carry has no candidate to concentrate
on, so the row stays flat and $\hat c_i$ blurs glyphs that are not its own.

\subsection{The Duplicate Problem}
\label{sec:duplicates}
Two occurrences of a word share the same string and nearly identical glyphs,
so any score derived from a single query-box pair is all but tied, even with the
positional encoding $\mathrm{PE}(i)$, as the boxes carry no transcript index.
Disambiguation
therefore requires context, which WordPin exploits at three widening scopes.
At the query level, local context (below) incorporates transcript neighbors.
At the score level, neighboring predictions constrain one another
(\S\ref{sec:paw}). At the assignment level, a one-to-one assignment
guided by a reading-order prior settles the remaining ties (\S\ref{sec:aga}).

\paragraph{Local context.}
Local context is injected by a single windowed self-attention layer over the
query sequence, masked to a
$\pm\delta$ reading-order window. Each query thereby absorbs its immediate
neighbors, so occurrences that differ in context, such as ``the'' in ``the
cat'' versus ``the dog'', are mapped to distinct vectors before the global
layer mixes them.

\subsection{Page-Adjacency Walk (PAW)}
\label{sec:paw}
\begin{figure}[t]
  \centering
  \includegraphics[width=\columnwidth]{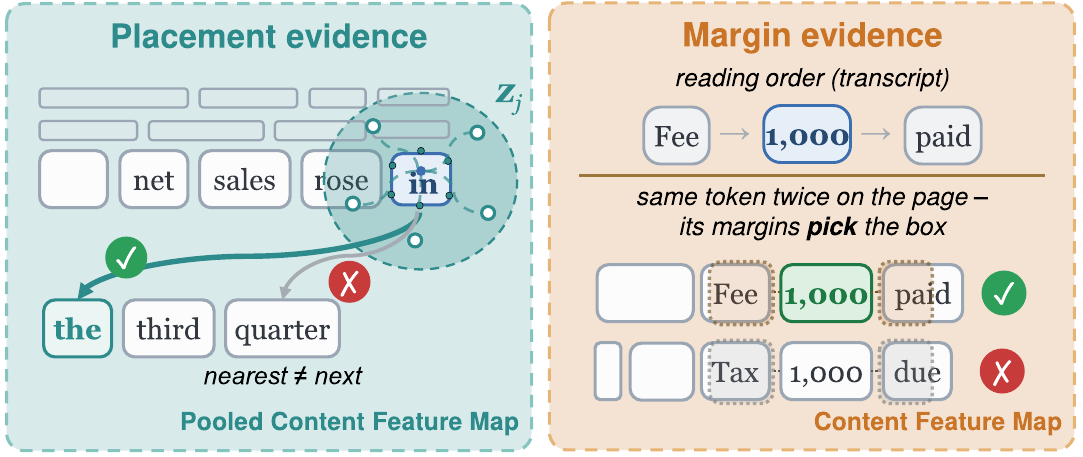}
  \caption{The two signals of the PAW map $M$.
  \textbf{Placement evidence} ($\mathrm{place}$), read from the pooled
  content feature map, where a descriptor $z_j$ sampled around box $j$
  scores the reading successor, thus ``in''\,$\to$\,``the'', not the
  nearer ``quarter''.
  \textbf{Margin evidence} ($\mathrm{sim}$), read from the content
  feature map itself, where a repeated word (``1{,}000'') is told
  apart by the words printed beside it.
  }
  \label{fig:paw}
\end{figure}

The candidate boxes are unordered, whereas the transcript imposes a reading
order on words. We recover a compatible order over boxes by predicting, for
each box, its reading successor. Reading-order estimation has been
studied on its own~\cite{wang2021layoutreader}, yet it presumes the word-box
pairing we seek, so we learn the order here as a successor prior, encoded as a
transition matrix $M$
whose entry $M[j,l]$ scores box $l$ as the successor of box $j$.
Because consecutive transcript words occupy consecutive boxes, the belief
$A_{i-1}$ of word $i{-}1$ over candidates (\S\ref{sec:base}) predicts the box
of word $i$ once propagated through $M$, and $A_{i+1}$ contributes the
symmetric prediction through $M^{\top}$. Both are added to the score with a
learned weight $\alpha$,
\begin{equation}
s[i,\cdot] \;\leftarrow\; s[i,\cdot] \;+\;
\alpha\big(A_{i-1}M + A_{i+1}M^{\top}\big),
\end{equation}
in a single simultaneous update over all words. Unique words, placed with high
confidence, thereby propagate that confidence to their ambiguous neighbors. We
construct $M$ from two signals, placement evidence for where the
successor lies and margin evidence for what it reads (Figure~\ref{fig:paw}).

\paragraph{Placement evidence.}
The successor of box $j$ is largely determined by its position in the layout,
a mid-line box being followed by the box to its right and a line-final box by
the start of the next line. We encode this position from a pooled feature map,
a coarsened copy of $F$. Around box $j$ we sample this map at points reaching
from the adjacent word to the adjacent block (Figure~\ref{fig:paw}). The
samples form a placement descriptor $z_j$, whose exact composition is deferred
to the appendix. A successor head projects descriptors through $g_a$ and $g_b$
and scores box pairs by inner product,
\begin{equation}
\mathrm{place}[j,l] \;=\; g_a(z_j)^{\top}\,g_b(z_l),
\end{equation}
yielding a $K \times K$ matrix in which row $j$ ranks candidate successors of
$j$. The two projections make the score directional, so $\mathrm{place}[j,l]$
need not equal $\mathrm{place}[l,j]$. Because the transcript fixes the true
successor at training time, a cross-entropy on each row (\S\ref{sec:loss})
trains $\mathrm{place}$ to model reading succession rather than mere spatial
proximity.

\paragraph{Margin evidence.}
Placement evidence localizes the successor at a coarse scale but not its
identity, which margin evidence supplies. Because words in reading succession
are usually adjacent on the page, the right margin of a box contains the start of its
successor and the left margin the end of its predecessor. For each candidate
$j$ we pool two margin strips from $F$, narrow cell-divided bands flanking its
box, and score candidate $l$ by the agreement between $j$'s right strip and
$l$'s content,
\begin{equation}
\mathrm{sim}_R[j,l] \;=\; \tau \log \sum_{t} \exp\!\Big(
\phi\big(\mathrm{strip}_R(j)_t\big)^{\top} \psi(c_l) \,\big/\, \tau \Big),
\end{equation}
a soft maximum over the strip cells, where $\mathrm{strip}_R(j)_t$ is the
$t$-th cell, $c_l$ the content feature of $l$, $\phi$ and $\psi$ learned
projections, and $\tau$ a learned temperature. The mirrored term
$\mathrm{sim}_L[j,l]$ tests $l$'s left strip against $j$, and we set
$\mathrm{sim} = \mathrm{sim}_R + \mathrm{sim}_L$. A repeated word is
disambiguated by the words beside it.

\begin{figure}[t]
  \centering
  \includegraphics[width=\columnwidth]{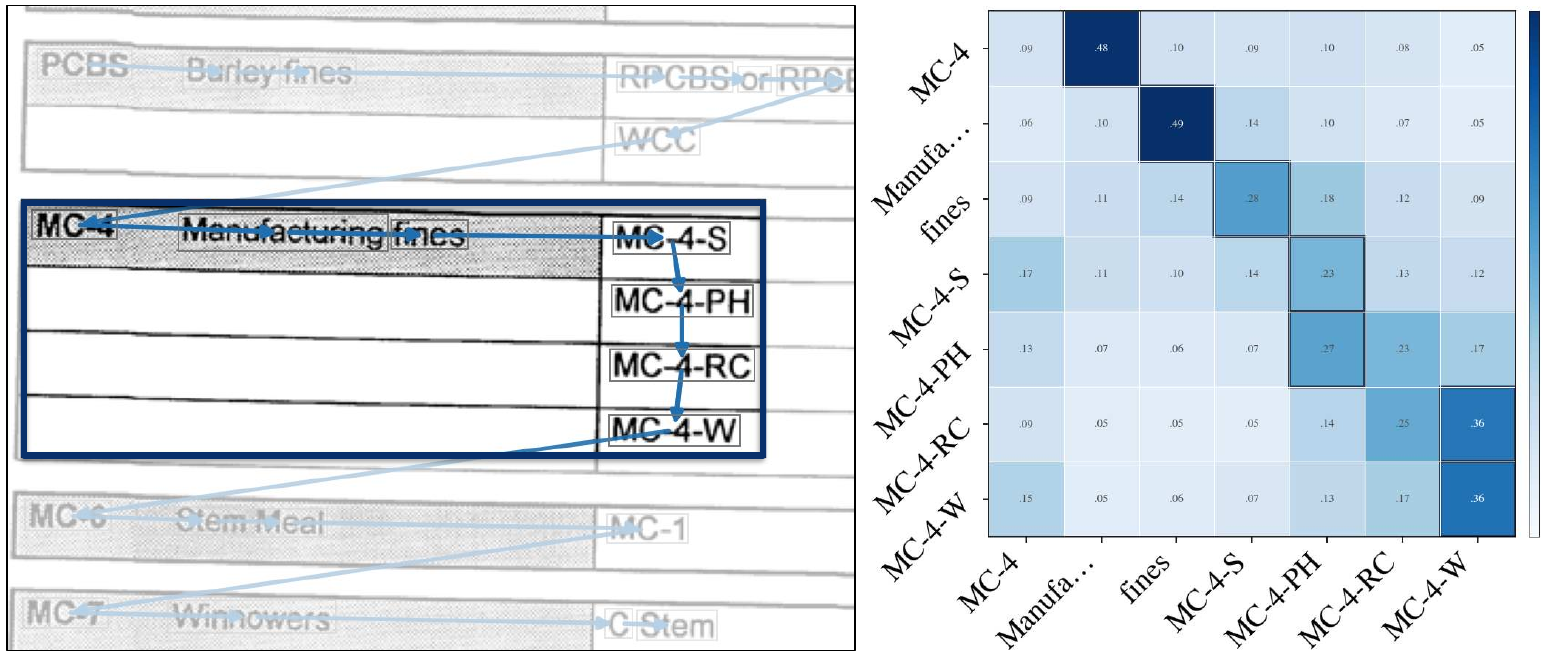}
  \caption{Learned $M$ on a real page. Each box points to its
  top successor under $M$ (blue); the dark blue boxed region is enlarged as the
  successor-probability matrix $\mathrm{succ}(M)$ (temperature-scaled). More examples in the appendix.}
  \label{fig:paw_real}
\end{figure}

Margin agreement is informative only for boxes that could plausibly be
adjacent, since a distant box with the same characters would otherwise score
equally. We therefore gate $\mathrm{sim}$ by placement evidence. A softmax over
$K$ candidates would flatten the gate toward $1/K$, so we normalize each row
against its maximum instead,
\begin{equation}
\gamma[j,l] \;=\; \exp\big(\mathrm{place}[j,l] \;-\;
\max_{l'}\,\mathrm{place}[j,l']\big),
\end{equation}
which equals one at the top-scoring successor and decays below it. The gated
margin term enters $M$ as
\begin{equation}
M[j,l] \;=\; \mathrm{place}[j,l] \;+\; \mu\,\mathrm{sim}[j,l]\,\gamma[j,l],
\end{equation}
with $\mu$ a learned positive weight. On a real page, following
each box to its highest-scoring successor under $M$ traces out the reading
order (Figure~\ref{fig:paw_real}).

\subsection{Adjacency-Guided Assignment (AGA)}
\label{sec:aga}
After scoring, unique words are matched with high confidence, whereas duplicates remain. PAW sharpens the scores but leaves one source of evidence untapped. A page places each word once, so words map to boxes one-to-one, and that exclusivity already separates the duplicates by forcing distinct occurrences onto distinct boxes. Maximizing the total score under this constraint is solved optimally by the Hungarian algorithm~\cite{kuhn1955hungarian}, yet exclusivity alone does not settle which occurrence belongs to which box.

What distinguishes the duplicates is not their text but their reading-order neighbors, as the occurrences are followed by different, unique words whose boxes are unambiguous. This adjacency is what PAW has already estimated in the transition matrix $M$ (\S\ref{sec:paw}), which we reuse at the assignment level. An assignment is preferred when words consecutive in the transcript land on boxes that $M$ judges adjacent, so a word's unambiguous neighbors pull each ambiguous duplicate onto the box that continues the reading order. We read $M$ as a distribution over successors by its row-wise softmax, $\mathrm{succ}[j,l] = \mathrm{softmax}(M[j,\cdot])[l]$, the evidence that box $l$ is read right after box $j$. We then reward assignments whose consecutive words respect this order,
\begin{equation}
\max_{\{j_i\}} \; \sum_i s[i, j_i] \;+\; \lambda \sum_i \mathrm{succ}[\,j_i,\, j_{i+1}\,],
\end{equation}
with $j_i$ the box assigned to word $i$ under the one-to-one constraint above, $\lambda$ the reward weight, and $i$ ranging over the words the presence head accepts. The second term couples neighboring assignments, making it a quadratic assignment problem, in general NP-hard, so a single Hungarian solve no longer applies. Rather than seek the exact optimum, we approximate it with a simultaneous variant of iterated conditional modes (ICM)~\cite{besag1986icm}. With every word's neighbors held at the previous round's boxes, the reward becomes a per-word bonus and each round reduces to an ordinary assignment on adjusted scores,
\begin{equation}
\tilde{s}[i,j] \;=\; s[i,j] \;+\; \lambda\big(\mathrm{succ}[\,j_{i-1}, j\,] \;+\; \mathrm{succ}[\,j, j_{i+1}\,]\big),
\end{equation}
which Hungarian solves optimally, and we iterate for a few rounds. The plain assignment ($\lambda{=}0$) is the first round and we keep the highest-scoring one, so the reward can only raise the objective, never lower it. The step is training-free, as $M$ comes from the already-trained PAW head and assignment runs only at inference.

\subsection{Training Objective}
\label{sec:loss}
The matcher is trained
with a selection cross-entropy over candidates, whose soft targets are the
IoUs above a threshold that absorb near-duplicate proposals, together with L1
and GIoU losses on the softly selected box and a binary cross-entropy on
presence against hallucinated words injected into the transcript.
The proposal generator is fine-tuned jointly, each ground-truth box
attracting its best-overlapping proposal under the same L1 and GIoU and
raising its objectness. An aggregation cross-entropy (ACE)~\cite{xie2019ace}
supervises the content embeddings with the characters in each box, keeping the
content channel glyph-aware. 
PAW adds a single cross-entropy on each row of $\mathrm{place}$.
More details are described in the appendix.

\begin{table*}[t]
  \centering
  \small
  \begin{tabular}{l ccccc c c}
    \toprule
    Method & Receipt & Form & Document & Book & Archive & Avg (Acc/DA) & Time(s) \\
    \midrule
    Geometric order                               & 17.7\,/\,10.2 & 17.9\,/\,14.4 & 8.6\,/\,8.2 & 29.3\,/\,27.7 & 18.9\,/\,16.1 & 17.8\,/\,15.2 & 0.04 \\
    Spotter+Anchor                                & 88.1\,/\,76.7 & 82.2\,/\,74.6 & 92.3\,/\,89.5 & 95.3\,/\,92.8 & 92.4\,/\,91.6 & 90.4\,/\,87.1 & 0.05 \\
    \quad with LayoutReader order                 & 88.1\,/\,76.8 & 82.0\,/\,74.2 & 89.6\,/\,84.9 & 93.9\,/\,90.0 & 91.8\,/\,90.3 & 89.1\,/\,84.6 & 0.09 \\
    Detector+Anchor$^\ddagger$                    & 92.8\,/\,88.2 & 89.8\,/\,84.0 & 94.0\,/\,92.3 & 96.3\,/\,94.2 & 95.2\,/\,95.5 & 93.7\,/\,91.6 & 0.45 \\
    \midrule
    Gemini-3.1-Pro$^\dagger$   & 86.9\,/\,82.1 & 68.9\,/\,62.2 & 30.6\,/\,26.1 & 42.4\,/\,34.9 & 64.2\,/\,59.9 & 53.4\,/\,44.0 & 41.6 \\
    GPT-5.6-Sol$^\dagger$     & 85.0\,/\,81.1 & 61.8\,/\,53.7 & 28.4\,/\,24.0 & 36.2\,/\,28.4 & 50.4\,/\,44.5 & 47.7\,/\,37.9 & 80.9 \\
    \midrule
    WordPin (ours)                                & \textbf{98.6}\,/\,\textbf{97.3} & \textbf{96.0}\,/\,\textbf{94.1} & \textbf{98.7}\,/\,\textbf{98.6} & \textbf{99.3}\,/\,\textbf{99.0} & \textbf{98.4}\,/\,\textbf{98.7} & \textbf{98.2}\,/\,\textbf{97.9} & 0.13 \\
    \bottomrule
  \end{tabular}
  \caption{Word grounding on the five-domain benchmark. Per-domain cells
  report Acc\,/\,DA (\%) and Avg is word-weighted, not a domain average.
  Time is wall-clock seconds per page, on one NVIDIA B200 except the API rows
  ($^\dagger$). All systems receive the page image and the full transcript,
  and no row's time includes the cost of producing that transcript.
  $^\ddagger$Our box encoder trained on the same data as a word detector,
  with docTR recognition and Anchor alignment.}
  \label{tab:main}
\end{table*}

\section{Experiments}
\label{sec:experiments}

\subsection{Datasets}
\label{sec:benchmark}
This task requires supervision that no existing dataset provides. OCR datasets annotate a page as a set of boxes in geometric order, whereas a VLM transcript is a single stream in reading order, and grounding it demands the correspondence between each transcript word and its box. ReadingBank~\cite{wang2021layoutreader} pairs word boxes with a reading order, but takes both from the underlying Word files rather than from a VLM transcript, whose spelling, word breaks, and order may differ. We therefore construct and release a training corpus and an evaluation benchmark.

\paragraph{Training data.}
We assemble $\sim$127K document images from the olmOCR training corpus~\cite{poznanski2025olmocr}, spanning general documents (94.3K), books (15.4K), government transcripts (9.1K), and historical archives (8.3K). Transcripts are produced by LightOnOCR-2~\cite{taghadouini2026lightonocr}, an open VLM-OCR model, and word-box correspondences by an automatic pipeline detailed in the appendix. Automation enables this scale at the cost of unavoidable label noise.

\paragraph{Evaluation benchmark.}
Every evaluation page is collected and annotated by hand.
We read each page once with Gemini-3.1-Pro and keep its output exactly as written, after which annotators mark whether each word is present and draw a box for those that are. The 672 pages come from three public sources and span five document domains, namely receipts (SROIE~\cite{huang2019sroie}, 173), forms (FUNSD~\cite{jaume2019funsd}, 199), and general documents, books, and historical archives from the olmOCR eval split~\cite{poznanski2025olmocr} (100 each), totaling 143{,}816 evaluated words. The pages cover a wide range of layouts, and for 67{,}790 words, 47\% of the benchmark, the same string appears two or more times on its page.

\paragraph{Metrics.}
\textbf{Accuracy (Acc.)} is the fraction of the 143{,}816 evaluated words whose predicted box matches one of its own ground-truth boxes at IoU~$\geq$~0.5. \textbf{Duplicate accuracy (DA)} restricts Acc to these repeated words. It isolates the ambiguity of \S\ref{sec:duplicates} and is our headline metric.

\subsection{Implementation Details}
\label{sec:setup}
The content encoder builds its features on the regions the box encoder proposes, so the box encoder is pre-trained once before the full training and emits $K{=}1300$ proposals per page. The full model then trains for one epoch with AdamW (learning rate $10^{-4}$, batch size 12). The local context window is set to $\delta{=}3$. AGA runs with one fixed setting in every experiment (reward weight $\lambda{=}1$, three ICM rounds).

\subsection{Experimental Results}
\label{sec:comparison}
\paragraph{Compared methods.}
The lack of an established system for transcript-to-box grounding leaves no direct point of comparison, as query-by-string retrieval ranks regions for one string and leaves its occurrences interchangeable, so no assignment is defined. We therefore construct two baselines. Both use a public OCR system, Nemotron OCR v2~\cite{nvidia2026nemotronocr}, for word boxes and recognized strings. \emph{Geometric order} uses no string information, sorting the boxes top-to-bottom and left-to-right and assigning them to transcript words one to one, which serves as a lower bound on the task. \emph{Spotter+Anchor} also uses the recognized strings. A string that occurs exactly once in both the transcript and the OCR output identifies its word unambiguously, so such pairs are fixed first as \emph{anchors}; the words between two anchors are then matched to the boxes between them by edit distance, which also joins a word the spotter split across boxes. Spotter+Anchor thus pairs an external OCR system with explicit string matching, a strong prior for this task. To also cover a learned reading order, we replace its geometric order with that of LayoutReader~\cite{wang2021layoutreader}, trained on ReadingBank. Beyond these baselines we prompt the strongest VLMs, Gemini-3.1-Pro and GPT-5.6-Sol, for a box on every word, running each three times and reporting the best. The appendix gives details.

\paragraph{Quantitative results.}
Table~\ref{tab:main} reports word grounding on the five-domain benchmark. WordPin leads every column, averaging 98.2 Acc and 97.9 DA. Yet this work's premise is tested within each row, as the drop from Acc to DA is what repetition costs a system. That drop is 9.4 points for Gemini-3.1-Pro, 9.8 for GPT-5.6-Sol, 3.3 for Spotter+Anchor and 2.1 for Detector+Anchor, against 0.3 for WordPin. Repetition is therefore unsolved both at frontier scale and by explicit string matching. Detector+Anchor uses WordPin's own box encoder yet trails it by 4.5 Acc and 6.3 DA points.

Both constructed baselines take their order from page geometry and differ only in whether they also use string evidence.
Geometric order uses none, so a single extra or missing box shifts every word after it and no domain survives. Spotter+Anchor recovers the reading order wherever geometry matches it: on running prose its anchors are dense and the words between them follow, leaving it 4.0 Acc points behind WordPin on Book. Where a page is tabular and sparsely filled, geometry departs from the reading order, and the gap widens to 13.8 on Form and 10.5 on Receipt. WordPin remains accurate on the same pages because its order is learned rather than assumed, PAW predicting which box succeeds which from the page itself, and it spans only 3.3 points from its best domain to its worst against 13.1 for Spotter+Anchor. LayoutReader's learned order brings no gain, at 89.1\,/\,84.6.

Prompting the VLM for the same boxes inverts where the difficulty lies, as it is limited by page density rather than by layout. A dense page requires thousands of coordinates emitted autoregressively, and Gemini-3.1-Pro falls from 86.9 on Receipt, the sparsest domain and one where the baselines fall well behind, to 30.6 on Document. The constructed baselines and the prompted VLMs therefore fail on opposite pages, and WordPin is the only system that succeeds on both. It does so in one forward pass rather than one coordinate at a time, and runs roughly $320\times$ faster than the strongest prompted VLM. A natural alternative is to ask one VLM for grounded OCR, words and boxes together from the image alone. It fares no better: even on its easiest words, those it spells correctly and that occur once on the page, Gemini-3.1-Pro places only 83.3\% and GPT-5.6-Sol 54.5\%, against WordPin's 99\% on the same words, as the appendix shows.

\begin{figure*}[t]
  \centering
  \includegraphics[width=0.95\textwidth]{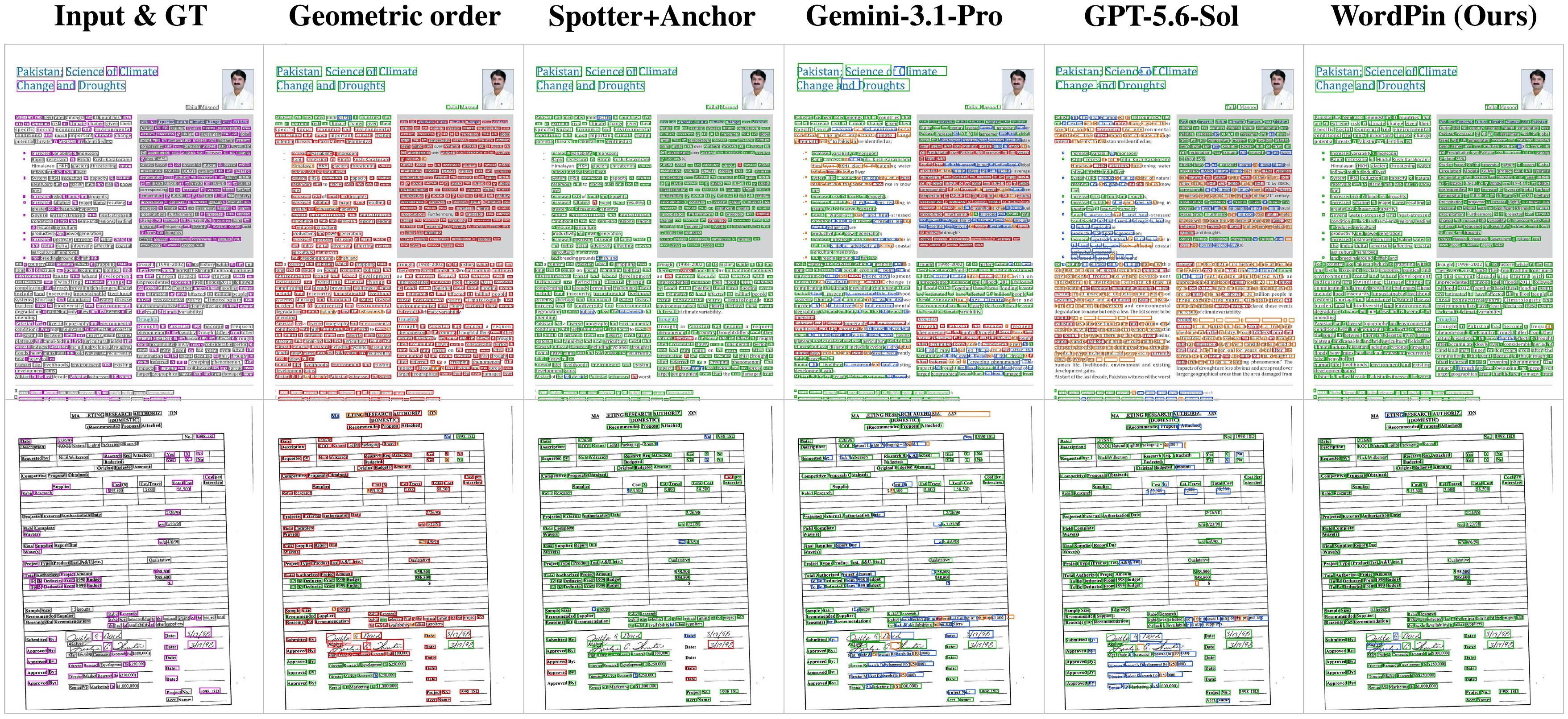}
  \caption{Qualitative comparison. In the Input \& GT column,
  \textcolor{qpurple}{\textbf{purple}} marks words whose string occurs
  more than once on the page. In the prediction columns,
  \textcolor{qgreen}{\textbf{green}} is correct,
  \textcolor{qblue}{\textbf{blue}} lies on the correct word but misses the IoU threshold,
  \textcolor{qred}{\textbf{red}} lies on a wrong word,
  \textcolor{qorange}{\textbf{orange}} misses its word, and a blank word received no box.
  Additional results are in the appendix.}
  \label{fig:qualitative}
\end{figure*}

\paragraph{Qualitative results.}
Figure~\ref{fig:qualitative} shows the predictions of every system on the same pages. Geometric order turns almost entirely red. Spotter+Anchor recovers most of the page, with some errors on the repeated words the Input \& GT column marks purple and a few words left blank. The prompted VLMs are wrong far more often: their boxes sit off the word they belong to, GPT-5.6-Sol's the more visibly, and on the dense page orange spreads across much of the text, with red scattered through it. WordPin remains correct on both pages.

\subsection{Ablation Studies}
\label{sec:ablation}
\begin{table}[t]
  \centering
  \small
  \begin{tabular}{@{}l ccc@{}}
    \toprule
     & Acc\,/\,DA & DA$_{\geq5}$ & DA$_{\geq10}$ \\
    \midrule
    \multicolumn{4}{@{}l}{\emph{Model (argmax)}} \\
    \quad Bare                          & 88.6\,/\,79.3 & 69.4 & 61.2 \\
    \quad Bare + local context          & 96.1\,/\,94.7 & 94.2 & 94.4 \\
    \quad Bare + PAW                    & 96.8\,/\,95.2 & 94.5 & 94.6 \\
    \quad Bare + both (full model)      & 97.7\,/\,96.9 & 96.8 & 96.8 \\
    \hspace{1.4em} with $M$ placement only & 96.6\,/\,95.1 & 94.7 & 95.0 \\
    \hspace{1.4em} with $M$ ungated margin & 93.2\,/\,89.9 & 88.5 & 88.6 \\
    \midrule
    \multicolumn{4}{@{}l}{\emph{Assignment (full model's scores)}} \\
    \quad Hungarian                     & 98.1\,/\,97.7 & 97.7 & 97.7 \\
    \quad AGA (ours)                    & \textbf{98.2\,/\,97.9} & \textbf{98.0} & \textbf{98.1} \\
    \bottomrule
  \end{tabular}
  \caption{Ablation studies. Each row changes one part of the
  model, its map $M$, or the assignment.}
  \label{tab:ablation}
\end{table}
Table~\ref{tab:ablation} reports two groups. Every row of the \emph{Model} block is a separate training run read by argmax, each word taking its best-scoring box independently, so the block measures the scores before any assignment. The \emph{Assignment} block reassigns those same scores without retraining. DA$_{\geq5}$ and DA$_{\geq10}$ restrict DA to words repeated at least five and ten times, 21\% and 11\% of all 143{,}816 benchmark words.

\paragraph{Components.}
The \emph{Model} block adds local context (\S\ref{sec:duplicates}) and PAW (\S\ref{sec:paw}) to the bare architecture one at a time, the first separating duplicates on the text side, the second on the page side. The bare architecture is the least accurate of all on repeated words, and the more often a word recurs the less accurate it becomes, reaching its lowest at ten occurrences or more. Adding either component alone closes most of that gap. Duplicate accuracy then stays constant regardless of how often a word occurs. Neither component subsumes the other, and the model is best with both. The improvement is larger on duplicate accuracy than on overall accuracy, and larger still on the most repeated words, matching what the two components are aimed at.

\paragraph{PAW map $M$.}
The indented rows rebuild $M$ from placement evidence, margin evidence, and the gate that couples them. Placement alone already reaches 96.6\,/\,95.1 by locating each successor coarsely. Adding the margin \emph{without} its gate is worse rather than better, falling to 93.2\,/\,89.9: ungated, the margin is compared against every candidate, so a distant box sharing the same characters scores like the true neighbor and only injects noise. The gate is what removes this, letting placement select which boxes the margin is read against, so the same signal instead sharpens the successor's identity and carries the gated map to the 97.7\,/\,96.9 of the row above.

\paragraph{Assignment.}
The full model's row is read by argmax, which ignores exclusivity, so two duplicates may take one box. Hungarian restores it and leaves 2.3 points of duplicate error. AGA removes part of what remains, and more of it the more often a word repeats, as the margin is wider on DA$_{\geq10}$ than on DA, and the appendix traces it over every repetition count. Hungarian solves the score-only objective exactly; AGA extends that objective by reusing the map $M$ that PAW already estimates, the reading order the scores cannot express. AGA decodes a page in 0.004\,s against Hungarian's 0.001\,s, negligible beside the 0.13\,s the model itself takes, so the prior is nearly free.

\begin{table}[t]
  \centering
  \small
  \begin{tabular}{@{}l ccc@{}}
    \toprule
    Transcript & Words & Diff. & Acc\,/\,DA \\
    \midrule
    Benchmark, all words & 143.8K & ---    & 98.2\,/\,97.9 \\
    \midrule
    \multicolumn{4}{@{}l}{\emph{Common subset (121.9K words with 58.9K repeated)}} \\
    Benchmark (Gemini)   & 143.8K & ---    & 99.1\,/\,98.9 \\
    LightOnOCR-2         & 144.1K & 13.2\% & 98.8\,/\,98.4 \\
    GLM-OCR              & 135.2K & 12.1\% & 98.7\,/\,98.2 \\
    Unlimited-OCR        & 143.9K & 12.2\% & 98.7\,/\,98.3 \\
    DeepSeek-OCR-2       & 146.5K & 24.0\% & 97.9\,/\,97.4 \\
    \bottomrule
  \end{tabular}
  \caption{VLM-OCR generalization (Acc\,/\,DA, \%).
  \emph{Words} is the transcript's length and \emph{Diff.}~how far it
  differs from the benchmark transcript, measured as word error rate.}
  \label{tab:backend}
\end{table}

\paragraph{VLM-OCR generalization.}
WordPin sees the VLM-OCR only through its transcript. Replacing the model should therefore leave grounding intact. Every number so far already tests this, as training transcripts come from LightOnOCR-2 and the benchmark transcript from Gemini-3.1-Pro (\S\ref{sec:benchmark}). Table~\ref{tab:backend} makes the test explicit, with four open models transcribing the same pages and one checkpoint reading all of them without retraining, namely LightOnOCR-2, GLM-OCR~\cite{duan2026glmocr}, Unlimited-OCR~\cite{yin2026unlimited}, and DeepSeek-OCR-2~\cite{wei2026deepseekocr2}. Their transcripts differ from the benchmark on 12 to 24\% of their words, counting formatting and word breaks as well as misreadings. Each transcript enters in full, since neighboring words act as context; only the benchmark carries ground truth, so every row is scored on the same 121.9K words (85\%) that align across all sources, lifting the benchmark from 98.2\,/\,97.9 to 99.1\,/\,98.9. No source falls more than 1.2\,/\,1.5 below it. The three transcripts that differ on about 12\% of their words land within 0.2 points of each other, whether or not WordPin trained on that source. DeepSeek-OCR-2 differs on twice as many words and accounts for the rest of that gap. Grounding therefore needs only a largely correct transcript. A more accurate model only moves its text closer to the benchmark, so one training run serves them all.

\section{Conclusion}
\label{sec:conclusion}
A VLM-OCR transcript specifies what a page contains but not where. We pose the recovery of these locations as \textbf{text-as-query grounding} and realize it in \textbf{WordPin}, which turns every transcript word into a query and grounds a whole page in one forward pass. Identical words share their text and glyphs, so WordPin separates them by surrounding context at three widening scopes: local context in the query, PAW in the score, and AGA in the assignment. Across five domains it grounds repeated words nearly as accurately as all words. It also runs roughly $320\times$ faster than prompting the VLM for the same boxes. Depending on the VLM only through its transcript, WordPin accepts any 
VLM-OCR model without modification.

\section*{Acknowledgements}
This research was partially supported by the Artificial Intelligence Industrial Convergence Agency (AICA) grant funded by the Korea government (MSIT) (National AI Data Center Project, No.~26-AD010104), and by the National IT Industry Promotion Agency (NIPA) grant funded by the Korea government (MSIT) through the 2026 AI Voucher Support Program (RQT-26-031725). This work was also supported by the National Research Foundation of Korea (NRF) grant funded by the Korea government (MSIT) (RS-2026-25597250).

\bibliographystyle{aaai2027}
\bibliography{aaai2027}

\clearpage
\appendix

\section{Implementation Details}
\label{supp:impl}

This appendix describes the components that the main text introduces only by
their role. All numbers below come from the released checkpoint, which was used
for every table in the paper and in this appendix.

\paragraph{Text encoding path.}
The lexical encoder holds a frozen embedding table taken from a
pretrained language model~\cite{yang2024qwen2}. A trainable linear map takes
each entry to $d{=}256$, and a small convolution followed by attention pooling
reduces the character sequence of a word to one vector $E_i$. The positional
term $\mathrm{PE}$ of the query is a sinusoidal encoding of the reading-order
index. The queries then pass through one windowed self-attention layer of 4
heads masked to $\delta{=}3$ neighbors on each side, and through two global
self-attention layers of 8 heads.

\paragraph{Visual encoding path.}
The box encoder is a ResNet-50 backbone followed by a deformable transformer
encoder~\cite{zhu2021deformabledetr} over four feature levels at a hidden width
of 256, pretrained on text detection over the training corpus of Appendix~B
before the grounding run and then fine-tuned jointly with the rest of the
model. Of the boxes it returns, we keep the $K{=}1300$ with the highest
objectness, a choice examined below. The content encoder is
a second encoder of the same architecture, pretrained on the same corpus for
recognition instead of detection, that produces a stride-8 feature map $F$ of
width 256, from which RoIAlign reads a fixed grid inside every candidate box and
a recognition head reduces it to the content feature $c_j$. In the visual key
$k_j = c_j + \mathrm{PE}_{\mathrm{box}}(b_j)$, each summand is projected and
layer-normalized before addition, which the main text omits from the equation
for clarity.

\paragraph{Placement descriptor (PAW).}
The pooled page map is $F$ put through two stride-2
convolutions, giving a stride-32, 32-channel copy that cannot resolve
glyph identity and reports only where text is present. The descriptor $z_j$ is
read from this map at 17 points around box $j$, its center together with eight
directions at radii of 4 and of 12 box heights, measured with the page-median
box height, at 32 channels per point ($17{\times}32$), reaching
from the adjacent word to the adjacent block. A $1{\times}1$ convolution reduces
the same map to a single channel of text occupancy, read in four directions at
six radii from 1 to 20 box heights ($4{\times}6$), which reports how far text
continues on each side. A stride-32 cell spans about a box
height, so this map places the neighboring block but not the gap beside the box,
and that gap separates a mid-line box from a line-final one.
The mean of the left and of the right margin strip ($2{\times}256$) is appended
for that near field, pooled already for margin evidence. The box coordinates (4)
and a layout index (1) complete the descriptor at 1085
dimensions. The index is computed from the candidate box geometry alone and
carries no learned parameters. Boxes are grouped into
horizontal bands, their horizontal extents are projected within each band, and
the index counts the low-coverage vertical gaps to the left of the box. The
successor head projects $z_j$ through two separate linear maps $g_a$ and $g_b$ to
64 dimensions, and $\mathrm{place}[j,l] = g_a(z_j)^{\top} g_b(z_l)$ is
directional as the two maps differ.

\paragraph{Margin evidence and the gate.}
Each box has two margin strips, one to its left and one to its right, that run
at its own vertical extent and reach outward by 4.0 times that height, divided
into 8 cells along that reach. The gate takes $\mathrm{place}$ with its gradient
detached, so margin evidence does not reshape the placement scores that select
where it is read.

\paragraph{Training objective.}
The matcher is trained with a selection cross-entropy over candidates whose soft
targets are the candidate IoUs above 0.5 (weight 2), an L1 (weight 5) and a
GIoU (weight 2) loss on the softly selected box, and a binary cross-entropy on
presence (weight 1). The detection loss on the box encoder enters at weight 2
and the aggregation cross-entropy~\cite{xie2019ace} on the content features at
weight 0.8. PAW adds one cross-entropy over the rows of $\mathrm{place}$
(weight 0.5), for which the transcript supplies the targets through a tie
between words and candidates: each word takes the candidate that best overlaps
its ground-truth box, and a word whose overlap falls below IoU~0.3 is left out.
The row of the candidate tied to word $i$ is then trained toward the candidate
tied to word $i{+}1$, so a row receives loss only when word $i$ and its
successor are both tied.

\paragraph{The presence head.}
The head is a two-layer perceptron of hidden width 128. The score row and the
pooled content enter it detached, so the presence loss shapes the head and not
the matcher.

\paragraph{Parameters.}
The checkpoint holds 238.3M parameters: 111.6M in the box encoder, 112.7M in the
content encoder, 12.0M in the text encoder, and 1.7M in the matcher, PAW
included, with the remainder in small training-only heads.

\paragraph{Hyperparameter sensitivity.}
Three hyperparameters are fixed across every experiment, namely the candidate
pool at $K{=}1300$, AGA's reward weight at $\lambda{=}1$, and iterated
conditional modes at three rounds. We swept the pool from 800 to 1600 proposals,
the weight from $0.5$ to $2$, and the rounds from one to ten, each with the rest
held fixed. Accuracy rises from 97.0 at $K{=}800$ to 98.2 at $K{=}1200$ and
holds at 98.2 through 1600, and neither the weight nor the round count moves it
by more than $0.03$ points, so the reported values sit inside a flat region
rather than at a peak.

\paragraph{Compute and reproducibility.}
WordPin trains and runs on one NVIDIA B200 under Python 3.11, PyTorch 2.9.1, and
CUDA 13.0, with the seed fixed at 0. Training takes about 40 hours on that
single card, and the 0.13\,s per page of the main table is measured on the same
card.

\section{Datasets}
\label{supp:corpus}

\paragraph{Training split.}
The main text gives the size and the domain breakdown of the training corpus.
Each training example consists of a page image, its transcript, and a word-box
correspondence. No page of the benchmark appears in the corpus. The benchmark's
olmOCR pages come from the evaluation split, and its receipts and forms come
from other sources, so those two domains are never seen in training.

\paragraph{From transcript to words.}
A parser turns the transcript into the word sequence $W$, splitting on
whitespace with punctuation attached, so a word such as \texttt{Total:} keeps
its colon. Where the transcript carries markdown or HTML, the formatting is
dropped before the split, so a table's cells split like running text. The same
parser builds the training labels and prepares the input that every system
compared in the main text receives.

\paragraph{Automatic word-box correspondence.}
The $\sim$127K training pages are too many to annotate by hand, so two models
build the labels. Nemotron OCR v2~\cite{nvidia2026nemotronocr} finds the word
boxes on a page and reads the text inside each one, and
LightOnOCR-2~\cite{taghadouini2026lightonocr} writes the transcript of the same
page. That leaves a list of boxes on one side and a reading-ordered list of
words on the other, which we pair by their strings. A string that occurs exactly
once on each side identifies its word unambiguously, so those pairs are fixed
first, and the words between them are filled in
by edit distance, which is the \emph{Spotter+Anchor} algorithm of the main
table. Most words and boxes are paired this way, and some are left over. Each
leftover box goes to Gemini-3.0-Flash together with the page image and its
candidate words, which picks the one that fits or picks none. A word that ends
up paired with nothing is marked absent and gets no box to learn from.

\paragraph{Label noise.}
Neither side of the pairing is ground truth, so the labels carry error. The
detector and the transcription model read the same page independently, so they
recognize the same region as different characters, disagree on whether a region
holds one word or two, and impose different orders on the page. Pairing is
therefore a decision between two imperfect lists rather than a lookup of a known
answer, and at this scale its errors are not verified one by one. Two properties
limit their effect. A word that no box accepts is marked absent rather than
assigned a wrong box, so an unresolved case withholds supervision instead of
supplying a false target. The evaluation benchmark is annotated by hand
throughout, so every number reported in the paper is measured against verified
labels rather than against this pipeline.

\paragraph{Benchmark pages.}
The main text gives the sources and the totals. From each source we take pages
in a fixed order rather than choose them by content. Table~\ref{tab:bench}
reports what that produced. Duplication is not spread evenly, running from 31\%
of the words on a receipt to 58\% on a general document.

\begin{table}[t]
  \centering
  \caption{\textbf{Benchmark composition.} \emph{Repeated} counts words whose
  string appears two or more times on their own page, which is what duplicate
  accuracy is measured over.}
  \label{tab:bench}
  \begin{tabular}{@{}l r r r r@{}}
    \toprule
    Domain & Pages & Words & Repeated & Share \\
    \midrule
    Receipt  & 173 & 19{,}348 &  6{,}047 & 31.3\% \\
    Form     & 199 & 29{,}089 & 10{,}536 & 36.2\% \\
    Document & 100 & 42{,}363 & 24{,}650 & 58.2\% \\
    Book     & 100 & 31{,}950 & 16{,}041 & 50.2\% \\
    Archive  & 100 & 21{,}066 & 10{,}516 & 49.9\% \\
    \midrule
    Total    & 672 & 143{,}816 & 67{,}790 & 47.1\% \\
    \bottomrule
  \end{tabular}
\end{table}

\paragraph{Annotation.}
The benchmark is built by the same pipeline. What differs is that the
transcript comes from Gemini-3.1-Pro instead of LightOnOCR-2, and that a person
goes through the result afterward. Every word is compared against the page
image and corrected where the pipeline got it wrong. A word the transcript
hallucinates has no box on the page, so it is removed.

\paragraph{Words with more than one box.}
A word broken by a line break or a hyphen is printed as two pieces and
therefore has two ground-truth boxes. There are 632 such words, which is 0.44\%
of the benchmark. Appendix~C states how they are scored.

\begin{table*}[!t]
  \centering
  \caption{\textbf{Sensitivity to the IoU threshold.} Each cell is
  Acc\,/\,DA (\%) at that IoU threshold over the same 143{,}816 words.
  \emph{Center} is the fraction of words whose predicted box has its center
  inside the ground-truth box, and \emph{mean IoU} averages the IoU of every
  scored word. Every column rescores the same stored predictions, the prompted
  VLMs keeping the run the main text reports.}
  \label{tab:tau}
  \begin{tabular}{l ccc cc}
    \toprule
    System & IoU\,$\geq$\,0.3 & IoU\,$\geq$\,0.5 & IoU\,$\geq$\,0.75 & Center & Mean IoU \\
    \midrule
    Geometric order & 18.30\,/\,15.49 & 17.81\,/\,15.17 & 14.03\,/\,12.25 & 18.39 & 0.148 \\
    Spotter+Anchor  & 92.54\,/\,88.93 & 90.36\,/\,87.14 & 71.49\,/\,70.05 & 92.54 & 0.748 \\
    Gemini-3.1-Pro  & 63.95\,/\,54.99 & 53.44\,/\,44.03 & 24.25\,/\,18.19 & 65.09 & 0.447 \\
    GPT-5.6-Sol     & 60.95\,/\,51.01 & 47.73\,/\,37.93 & 17.79\,/\,12.69 & 63.74 & 0.412 \\
    WordPin (ours)  & \textbf{99.22}\,/\,\textbf{98.96} & \textbf{98.22}\,/\,\textbf{97.90} & \textbf{80.02}\,/\,\textbf{77.41} & \textbf{99.25} & \textbf{0.814} \\
    \bottomrule
  \end{tabular}
\end{table*}

\paragraph{Release.}
We release the training corpus and the benchmark, each with its page images and
word-box correspondences, along with the code and the trained checkpoint.

\section{Metric Robustness}
\label{supp:metric}

\paragraph{The IoU threshold.}
A predicted box counts as correct at IoU~$\geq$~0.5, which is the threshold
grounding work scores against~\cite{peng2023kosmos2,wang2023tgdoc,zhou2025dogr}
and which we adopt unchanged. Word boxes are small, so a constant offset of a
few pixels moves the IoU far more than the same offset would on an object box,
and the choice is worth testing. Table~\ref{tab:tau} rescores the same
predictions at three thresholds and by two measures that use no threshold at
all, namely the center-hit, which asks only whether the predicted box's center
falls inside the ground-truth box, and the mean IoU. The ordering is the same
under all five, so it is not the threshold that produces it.

What the threshold does change is how much of each system's error is a near
miss. Relaxing it from 0.5 to 0.3 returns 10.5 points to Gemini-3.1-Pro and
13.2 to GPT-5.6-Sol against 1.0 for WordPin, so a box that lands on the right
word yet too loosely to clear 0.5 is more common for the prompted VLMs than for
the other systems. That accounts for part of their gap and not all of it, as
their box centers fall inside the correct word 64 to 65\% of the time, leaving
the larger share of what they miss to boxes placed away from the word.
Tightening the threshold to 0.75 costs every system heavily.

\paragraph{Words with more than one box.}
A word split across a line break has two ground-truth boxes while the model
emits one, so we score it correct when the prediction reaches the threshold on
\emph{any} fragment, which is what the main text's ``matches a ground-truth
box'' means. Scoring only the fragment of largest area changes the totals by
about 0.1 point.

\paragraph{Reliability.}
The 1300 candidate boxes cover 99.1\% of the benchmark words at
IoU~$\geq$~0.5, the most that any assignment over them could reach. Per page,
WordPin's Acc has a median of 99.0\%, and 89.0\% of the 672 pages reach 95\% or
more. Resampling the pages 10{,}000 times gives 95\% confidence intervals of
[97.98, 98.45] for Acc and [97.60, 98.20] for DA, and of [+0.06, +0.12] and
[+0.11, +0.23] for the gain of AGA over Hungarian on the two metrics.

\begin{table*}[!t]
  \centering
  \caption{\textbf{Two arrangements of the same evidence.} Acc\,/\,DA (\%) per
  domain. Both rows read the same word boxes and recognized strings under the
  same similarity and the same threshold, and differ only in how the
  correspondence is formed. Spotter+Anchor is the row of the main table.}
  \label{tab:dp}
  \begin{tabular}{l cccccc}
    \toprule
    Method & Receipt & Form & Document & Book & Archive & Avg (Acc/DA) \\
    \midrule
    Spotter+DP     & 87.6\,/\,\textbf{78.7} & 76.6\,/\,72.0 & 72.8\,/\,71.8 & 92.5\,/\,90.3 & 89.4\,/\,89.5 & 82.4\,/\,79.6 \\
    Spotter+Anchor & \textbf{88.1}\,/\,76.7 & \textbf{82.2}\,/\,\textbf{74.6} & \textbf{92.3}\,/\,\textbf{89.5} & \textbf{95.3}\,/\,\textbf{92.8} & \textbf{92.4}\,/\,\textbf{91.6} & \textbf{90.4}\,/\,\textbf{87.1} \\
    \bottomrule
  \end{tabular}
\end{table*}

\section{Constructed Baseline Protocol}
\label{supp:constructed}

The two constructed baselines of the main table, Geometric order and
Spotter+Anchor, consume the same word-level OCR output, namely the boxes and recognized strings of Nemotron OCR
v2~\cite{nvidia2026nemotronocr} (English word-level variant). We first sort the
boxes into geometric order, grouping boxes whose vertical overlap exceeds
half the smaller height into one row and ordering the rows top to bottom and
the boxes within a row left to right.

\paragraph{Geometric order.}
The sorted boxes are assigned to the transcript words one to one and in order,
and words beyond the number of boxes are marked absent. The baseline assumes that
the $i$-th box read is the $i$-th word transcribed, so a single granularity
mismatch, one word split into two boxes or two words merged into one, shifts
every later assignment.

\begin{algorithm}[!ht]
\caption{\textbf{Spotter+Anchor.} Four stages, each running on whatever the
previous one left unpaired. $\mathrm{sim}$ is edit similarity,
$\mathrm{region}(a,a')$ the page area two anchors enclose with the neighboring
column left out, and $\mathrm{near}$ the test that a box sits beside that of a
word already paired near it in the transcript.}
\label{alg:sa}
\begin{algorithmic}[1]
\REQUIRE words $W$ in reading order, boxes $D$ with recognized strings
\ENSURE a pairing, every word left over marked absent
\STATE sort $D$ into geometric reading order
\STATE \emph{Anchors.} pair every string of two characters or more unique in
both $W$ and $D$, case-preserving then normalized
\FORALL{consecutive anchor pairs $(a,a')$}
    \STATE \emph{Segment.} $W_{\mathrm{seg}}, D_{\mathrm{seg}} \leftarrow$ the
    unpaired words between $a$ and $a'$, the unpaired boxes in
    $\mathrm{region}(a,a')$
    \STATE pair strings unique within the segment, then the rest greedily at
    $\mathrm{sim} \geq 0.5$, ties by reading order
    \STATE pair merges at $\mathrm{sim} \geq 0.7$, one word to $\leq 6$
    adjacent boxes or $\leq 6$ adjacent words to one box
\ENDFOR
\STATE \emph{Neighbors.} pair what remains at $\mathrm{sim} \geq 0.5$, only
where $\mathrm{near}$ holds
\STATE \emph{Stripped.} pair what remains on letters and digits alone, again
only where $\mathrm{near}$ holds
\end{algorithmic}
\end{algorithm}

\paragraph{Spotter+Anchor.}
Algorithm~\ref{alg:sa} states the four stages, ordered by how much the string
evidence can be trusted. A string occurring exactly once on each side identifies
its word with no further evidence, so those pairs are fixed first and serve as
anchors for the stages that follow. $\mathrm{sim}$ is the edit similarity
$1 - \mathrm{lev}(a,b)/\max(|a|,|b|)$, with $\mathrm{lev}$ the Levenshtein
distance between strings $a$ and $b$ and $|\cdot|$ their length. Where a merge
pairs one word with several boxes, the largest of them is the word's prediction.
The ground truth is never consulted at any stage. Words the last stage leaves
unpaired are marked absent, and every constant of the algorithm is fixed across
datasets rather than tuned per domain.

\paragraph{Pairing by dynamic programming.}
Anchors are not the only way to pair the two sequences. The transcript and the
boxes are each an ordered list, so the two can be aligned end to end by dynamic
programming~\cite{needleman1970alignment}, walking both at once and at every
step either pairing the current word with the current box or skipping one of
them, which is how two disagreeing sequences are usually reconciled.
\emph{Spotter+DP} does exactly that, over the same detection input, the same
edit similarity, and the same acceptance threshold as Spotter+Anchor, so the two
arrangements differ only in how the correspondence is formed.
Table~\ref{tab:dp} scores both, and Spotter+DP falls 8.0 points behind. The
deficit is not spread evenly, running from 0.5 on receipts, whose pages read
straight down one column, to 19.5 on general documents, whose pages carry
columns that the geometric order cuts across. A walk that only moves forward has
no move for a column break, so the deficit follows the layout rather than the
text. We therefore take the stronger of the two arrangements, Spotter+Anchor, as
the constructed baseline of the main table.

\paragraph{Learned reading order.}
The main table also reports Spotter+Anchor with the order predicted by
LayoutReader~\cite{wang2021layoutreader} in place of the geometric order. We use
its public implementation, built on LayoutLMv3~\cite{huang2022layoutlmv3} and
trained on ReadingBank, which reads the box coordinates alone and predicts the
reading position of every box. Its input holds at most 510 boxes, so a page
with more is cut into chunks of 510 in geometric order, each chunk is ordered on
its own, and the chunks are concatenated; this affects 35 Document pages, 8 Book
pages, and 1 Archive page. Everything after the order is unchanged.
Table~\ref{tab:main} of the main text reports it per domain, and it raises
the Acc of no domain over the geometric order.

\paragraph{Spotter variants.}
The spotter is the one input that the constructed baselines take from outside,
so Table~\ref{tab:spotters} varies it with the page image, the transcript, and
the alignment held fixed. \emph{Box recall} is the fraction of ground-truth
words that some box covers at IoU~$\geq$~0.5, an upper bound on Acc for any
alignment over those boxes. docTR~\cite{doctr2021} is a second word-level OCR
system. In \emph{Detector+Anchor}, our box encoder (\S\ref{sec:base}), trained on the same
data as WordPin, serves as the word detector: its 1300 proposals pass
non-maximum suppression at IoU~0.5 and an objectness threshold of 0.4, the value
that maximizes F1 against the ground truth (recall 96.6\%, precision 95.1\%),
which favors the baseline. PARSeq~\cite{bautista2022parseq} from docTR reads
each kept box, and Anchor alignment follows. Florence-2~\cite{xiao2024florence2}
and GutenOCR~\cite{gutenocr2026} return line regions rather than word boxes from
full-page OCR. A line box reaches IoU~0.5 with a word only when that word fills
at least half of the line, as on a line of one word, so box recall falls below
60\% and caps Acc for any alignment over these boxes; the shortfall comes mostly from
the box granularity, not from the alignment. Their text-query modes, which
return a box for a given string, are evaluated in
Appendix~\ref{supp:prompt}. In the last block WordPin
reads the Nemotron boxes in place of its own proposals.

\begin{table}[t]
  \centering
  \small
  \caption{\textbf{Spotter variants} (Acc\,/\,DA, \%). Image, transcript, and
  alignment are fixed; only the boxes and their strings change. Box recall
  bounds Acc from above.}
  \label{tab:spotters}
  \begin{tabular}{@{}l c c@{}}
    \toprule
    Boxes & Box recall & Acc\,/\,DA \\
    \midrule
    \multicolumn{3}{@{}l}{\emph{Spotter+Anchor}} \\
    \quad Nemotron OCR v2            & 93.3 & 90.4\,/\,87.1 \\
    \quad \quad LayoutReader order   & 93.3 & 89.1\,/\,84.6 \\
    \quad docTR                      & 93.0 & 90.4\,/\,86.0 \\
    \quad Our box encoder + PARSeq   & 96.6 & 93.7\,/\,91.6 \\
    \quad Florence-2 (OCR, lines)    & 58.8 & 52.7\,/\,39.3 \\
    \quad GutenOCR (OCR, lines)      & 57.5 & 56.6\,/\,47.7 \\
    \midrule
    \multicolumn{3}{@{}l}{\emph{WordPin}} \\
    \quad Nemotron OCR v2 boxes      & 93.3 & 92.7\,/\,91.0 \\
    \quad Own proposals              & 99.1 & 98.2\,/\,97.9 \\
    \bottomrule
  \end{tabular}
\end{table}

\paragraph{Cost.}
The Spotter+Anchor time reported in the main table is the sum of two parts,
the OCR forward pass at $0.041$\,s per page on the same card and the matching at $0.006$\,s.
Geometric order adds $0.001$\,s to the same forward pass.

\begin{listing}[!ht]
\begin{lstlisting}[numbers=none]
[system]
You are a document OCR grounding specialist. You will
receive a document image and the list of words
transcribed from it, indexed r0, r1, r2, ...

Your task: for every word, output the bounding box of
that exact occurrence on the image. The words are given
in reading order; the same string may appear many times,
so use the order and the layout to pick the correct
instance.

Rules:
- One box per word index.
- {coord_line}
- If a word is not visible on the image, omit its index.
- Respond with ONLY JSON (no markdown fences, no
  explanation):
{"grounds": [{"r": 0, "box": [10, 20, 110, 45]},
             {"r": 1, "box": [120, 20, 180, 45]}, ...]}

[user]
Image size: {W} x {H}

WORDS (reading order):
  r0: Invoice
  r1: Total
  r2: 1,000
  ...
\end{lstlisting}
\caption{\textbf{The prompt for the prompted-VLM baseline.} The system
instruction and the user message of one call. The placeholder
\texttt{\{coord\_line\}} is replaced by the coordinate convention of the model
being prompted, and every transcript word is listed once, in reading order,
under the index the answer must use.}
\label{lst:prompt}
\end{listing}

\section{Prompted-VLM and Grounding-Model Baselines}
\label{supp:prompt}

\paragraph{Task.}
The prompted VLM receives the page image and the full transcript with every
word indexed in reading order, and returns one box per index. The instruction
states the task, fixes the coordinate convention, tells the model that a string
may repeat and that order and layout are what separate the occurrences, and
allows a word to be omitted when it is not visible, so presence is scored as it
is for WordPin.
Prompt~\ref{lst:prompt} gives both parts of the call verbatim.

\paragraph{Coordinate conventions.}
Each model is prompted in the convention it was trained to emit, which is
$[y_1, x_1, y_2, x_2]$ normalized to 1000 for Gemini-3.1-Pro and pixels of the
given image for GPT-5.6-Sol. Both are converted to pixels before scoring. Every
page is sent at its original resolution, and we state the image size in the user
message so that a model working in pixels has the frame it needs.

\paragraph{Structured output.}
Both models are called with a JSON schema that fixes the field names, requiring
an array of objects with an integer index \texttt{r} and a four-number
\texttt{box}. Without the schema a model drifts to the field names of its own
convention, such as \texttt{box\_2d} or \texttt{point}, and whole answers are
lost at parse time. Forcing the schema removes that failure, so what the table
scores is the model's grounding rather than its formatting.

\paragraph{Decoding.}
We set the output limit to 65{,}536 tokens so that no answer is cut off.
Sampling is left at each model's default, so an answer varies between calls,
which is why we prompt each model three times and report its best run.

\begin{table*}[!t]
  \centering
  \caption{\textbf{Grounded OCR from the image alone.} Accuracy (\%) at
  IoU~$\geq$~0.5 over the words whose string occurs exactly once on the page and
  exactly once in the model's own output, so the word-box correspondence is
  forced and no matching enters the measurement. \emph{Words} is the size of that
  subset, \emph{Read} the fraction of the page's words the model spells as the
  transcript does, counted without any alignment, and \emph{Time} seconds per
  page. Each VLM is paired with WordPin scored on that same subset.}
  \label{tab:image-only-ocr}
  \begin{tabular}{l r r r @{\hspace{16pt}} c c c c c @{\hspace{10pt}} c}
    \toprule
    & \multicolumn{3}{c}{Subset and cost}
    & \multicolumn{6}{c}{Accuracy (\%) by domain} \\
    \cmidrule(lr){2-4} \cmidrule(l){5-10}
    System & Words & Read & Time & Receipt & Form & Document & Book & Archive & Avg \\
    \midrule
    Gemini-3.1-Pro & 61.7K & 94.0 & 44.1 & 94.7 & 84.1 & 74.6 & 81.6 & 82.6 & 83.3 \\
    \quad WordPin on the same words & & & 0.13 & 99.4 & 97.7 & 99.4 & 99.8 & 98.7 & \textbf{99.0} \\
    \midrule
    GPT-5.6-Sol & 62.8K & 96.4 & 73.9 & 85.0 & 60.6 & 40.5 & 43.4 & 42.4 & 54.5 \\
    \quad WordPin on the same words & & & 0.13 & 99.3 & 97.6 & 99.4 & 99.8 & 98.7 & \textbf{98.9} \\
    \bottomrule
  \end{tabular}
\end{table*}

\paragraph{Cost.}
Grounding one page costs Gemini-3.1-Pro 6{,}458 output tokens on average and
GPT-5.6-Sol 4{,}413, more than either spends on input, as a box is four numbers
emitted one token at a time for every word of the page. That is close to 30
output tokens per word regardless of the page, so the price of prompting rises
with the length of the transcript and not with the difficulty of the layout,
which is the cost structure the main text's timing column reflects.

\paragraph{Reading and placing in one pass.}
Every system of the main table is given the transcript, so that comparison
isolates grounding. A different question is whether the separate model is needed
at all, since a VLM prompted for grounded OCR returns words and boxes together
from the image alone. Scoring that output against the benchmark would ordinarily
mean matching the model's word sequence to the transcript, and the matcher would
then be part of what is measured. We avoid this by keeping only the words for
which no matching is needed. A string occurring exactly once among the page's
words and exactly once in the model's output admits a single pairing.
Table~\ref{tab:image-only-ocr} scores those words, each model receiving the page
image alone, with no transcript, and prompted to return every visible word
together with its box in the same coordinate convention.

The subset is a favorable one for the VLM. A word enters it only if
the model spelled it exactly as the transcript does, so the model's own
misreadings are excluded, and only if the string is unique on the page, so the
repetition this paper is about is excluded as well. Each model's subset covers
about 43\% of the benchmark. On words each model read correctly and cannot
confuse, Gemini-3.1-Pro places 83.3\% against WordPin's 99.0\%, and GPT-5.6-Sol
54.5\% against 98.9\%. Reading does not separate the two. Both spell more than
94\% of the page's words exactly as the transcript does, Gemini-3.1-Pro the
lower at 94.0\%, yet their placements differ far more than their transcriptions
do.
The difference therefore lies in the geometry, and it is hardest on the densest
pages. Both models are at their best on receipts and weakest on documents and
books, where a page runs to thousands of words and every box is four more
numbers to emit.

\paragraph{String-query grounding models.}
Document grounding models trained to return the box of a given text,
GutenOCR~\cite{gutenocr2026}, DocOwl~1.5~\cite{hu2024docowl15}, and
DOGR~\cite{zhou2025dogr}, offer another way to ground a transcript: query every
word and take the box returned. Each model is asked in the format of its own
training task, GutenOCR to find the occurrences of a string and DocOwl~1.5 and
DOGR for the bounding box of a text. A query carries only the string, so the
occurrences of a repeated word receive the same question and, as the main text
notes, no assignment is defined; we impose one. GutenOCR returns every
occurrence it finds, and we sort those boxes in geometric order and assign them
to the occurrences in transcript order, reusing the last box when they run
short. DocOwl~1.5 and DOGR return one box per query, so every occurrence of a
word receives the same box. Table~\ref{tab:grounders} scores the three on the
full benchmark. GutenOCR leads at 36.7\,/\,12.6, and its drop from Acc to DA,
24.1 points against 0.3 for WordPin, is the cost of the identical queries.
Florence-2~\cite{xiao2024florence2} has no text query for document text; its
phrase-grounding mode, built for object phrases in natural images, places
0.02\% of the words.

\begin{table}[t]
  \centering
  \small
  \caption{\textbf{String-query grounding models} on the full benchmark
  (Acc\,/\,DA, \%). Each transcript word is queried by its string alone.}
  \label{tab:grounders}
  \begin{tabular}{@{}l c@{}}
    \toprule
    System & Acc\,/\,DA \\
    \midrule
    GutenOCR                          & 36.7\,/\,12.6 \\
    DocOwl~1.5                        & 16.8\,/\,3.3 \\
    DOGR                              & 15.5\,/\,4.1 \\
    Florence-2 (phrase grounding)     & 0.02\,/\,0.01 \\
    \midrule
    Spotter+Anchor                    & 90.4\,/\,87.1 \\
    WordPin                           & 98.2\,/\,97.9 \\
    \bottomrule
  \end{tabular}
\end{table}

\section{AGA's Margin by Repetition Count}
\label{supp:assign}

The main text compares three ways of turning the score matrix into an
assignment, namely argmax, Hungarian, and AGA. Hungarian solves the score-only
assignment exactly, so it bounds every method that reads the scores alone, and
AGA passes that bound by reading the map as well.
Table~\ref{tab:supp_mult} traces the margin as the repetition threshold rises.
It widens monotonically from 0.17 on words printed at least twice to 0.47 on
words printed at least fifteen times, so the gain grows with repetition rather
than holding a constant offset.

\begin{table}[t]
  \centering
  \small
  \setlength{\tabcolsep}{5pt}
  \caption{\textbf{AGA's margin over Hungarian by repetition count.}
  Duplicate accuracy (\%) restricted to words printed at least $k$ times on
  their page, with $n$ the number of such words and \emph{share} their
  fraction of all 143{,}816 benchmark words. $\Delta$ is AGA minus Hungarian.
  All three decoders read the same scores from the same checkpoint, so the
  columns differ only in how the assignment is formed.}
  \label{tab:supp_mult}
  \begin{tabular}{@{}r r r r r r r@{}}
    \toprule
    $k$ & $n$ & share (\%) & argmax & Hungarian & AGA & $\Delta$ \\
    \midrule
     2 & 67{,}790 & 47.1 & 96.92 & 97.73 & 97.90 & 0.17 \\
     3 & 46{,}748 & 32.5 & 96.81 & 97.75 & 97.98 & 0.22 \\
     4 & 36{,}743 & 25.5 & 96.66 & 97.69 & 97.94 & 0.25 \\
     5 & 30{,}111 & 20.9 & 96.76 & 97.74 & 98.00 & 0.26 \\
     6 & 25{,}841 & 18.0 & 96.68 & 97.72 & 98.00 & 0.28 \\
     7 & 22{,}565 & 15.7 & 96.73 & 97.68 & 97.99 & 0.31 \\
     8 & 20{,}108 & 14.0 & 96.68 & 97.70 & 98.01 & 0.31 \\
     9 & 17{,}924 & 12.5 & 96.75 & 97.79 & 98.11 & 0.33 \\
    10 & 16{,}295 & 11.3 & 96.81 & 97.72 & 98.08 & 0.36 \\
    11 & 14{,}825 & 10.3 & 96.72 & 97.68 & 98.07 & 0.39 \\
    12 & 13{,}582 &  9.4 & 96.63 & 97.54 & 97.95 & 0.40 \\
    13 & 12{,}310 &  8.6 & 96.72 & 97.50 & 97.92 & 0.42 \\
    14 & 11{,}387 &  7.9 & 96.68 & 97.46 & 97.91 & 0.45 \\
    15 & 10{,}281 &  7.1 & 96.71 & 97.57 & 98.04 & \textbf{0.47} \\
    \bottomrule
  \end{tabular}
\end{table}

\section{Transcript Perturbation and Presence}
\label{supp:perturb}

WordPin sees the VLM-OCR only through its transcript, so what happens when that
transcript is wrong is a property of the method rather than of any particular
backend. Replacing the backend, as the main text does, moves several things at
once. Here we move one axis at a time and keep the ground truth fixed, deleting
words, inserting hallucinated ones, or corrupting characters, each at a stated
rate and drawn with a fixed seed. Inserted words carry no box, so they enter
accuracy nowhere and are scored only by whether the presence head rejects them.
Table~\ref{tab:perturb} reports all three axes. At one word in five, the
heaviest rate we test, accuracy falls by at most 0.8 points, and the presence
head rejects 93\% of inserted words while accepting 99.7\% of real ones. Read
as a detector of absent words at the 5\% insertion rate, the presence head
reaches 96.1\% precision, 94.0\% recall, and an F1 of 95.0.

\begin{table}[t]
  \centering
  \caption{\textbf{One axis of transcript corruption at a time.} \emph{Accepted}
  is the fraction of real words the presence head accepts, and \emph{rejected}
  the fraction of inserted words it rejects. Inserted words carry no box, so
  they enter the presence columns only.}
  \label{tab:perturb}
  \begin{tabular}{@{}l cc cc@{}}
    \toprule
    Transcript & Acc & DA & Accepted & Rejected \\
    \midrule
    Unchanged            & 98.22 & 97.90 & 99.8 & --- \\
    \midrule
    Delete 5\%            & 98.10 & 97.70 & 99.8 & --- \\
    Delete 10\%           & 97.88 & 97.35 & 99.8 & --- \\
    Delete 20\%           & 97.43 & 96.56 & 99.7 & --- \\
    \midrule
    Corrupt 5\%           & 98.18 & 97.81 & 99.8 & --- \\
    Corrupt 10\%          & 98.16 & 97.83 & 99.7 & --- \\
    Corrupt 20\%          & 98.08 & 97.65 & 99.6 & --- \\
    \midrule
    Insert 5\%            & 98.15 & 97.78 & 99.8 & 94.0 \\
    Insert 10\%           & 98.05 & 97.62 & 99.8 & 93.7 \\
    Insert 20\%           & 97.79 & 97.32 & 99.7 & 93.3 \\
    \bottomrule
  \end{tabular}
\end{table}

\paragraph{Each transcript on all of its words.}
Table~\ref{tab:backend} of the main text scores every transcript on the 121.9K
words that align across all sources, so that its rows are compared on the same
words. Table~\ref{tab:own} scores each source instead on every benchmark word it
aligns, including those the other sources miss. A word the source omits,
merges, or splits has no counterpart and cannot be scored, while a word it
misreads is scored as transcribed. Every source reaches 97.6 to 98.3 Acc on its
own words, against 98.2 for the benchmark transcript.

\begin{table}[t]
  \centering
  \small
  \caption{\textbf{Each transcript on all of its aligned words}
  (Acc\,/\,DA, \%). \emph{Aligned} is the number of benchmark words the source
  aligns and its share of the benchmark.}
  \label{tab:own}
  \begin{tabular}{@{}l c c@{}}
    \toprule
    Transcript & Aligned & Acc\,/\,DA \\
    \midrule
    Benchmark (Gemini) & 143.8K (100\%) & 98.2\,/\,97.9 \\
    LightOnOCR-2       & 136.8K (95.1\%) & 98.1\,/\,97.5 \\
    GLM-OCR            & 132.3K (92.0\%) & 98.3\,/\,97.7 \\
    Unlimited-OCR      & 137.0K (95.2\%) & 98.2\,/\,97.7 \\
    DeepSeek-OCR-2     & 129.8K (90.3\%) & 97.6\,/\,96.9 \\
    \bottomrule
  \end{tabular}
\end{table}

\section{External Evaluation on ReadingBank}
\label{supp:readingbank}

ReadingBank~\cite{wang2021layoutreader} pairs the words of Word documents with
their boxes and reading order, all taken from the documents' own metadata
rather than from a transcript of the rendered page. Only 99 of its page images
are public, born-digital pages at 72\,dpi, and we evaluate on these 99 pages,
19{,}953 words, without retraining. Each page's word sequence serves as the
transcript and its boxes as the ground truth. Because the words come from the
source file, every word has a box and none is misread, split, merged, missing,
or hallucinated, an input cleaner than a VLM transcript.

\begin{table}[t]
  \centering
  \small
  \caption{\textbf{ReadingBank, zero-shot} (99 public pages, 19{,}953 words;
  Acc\,/\,DA, \%). Box recall as in Table~\ref{tab:spotters}.}
  \label{tab:readingbank}
  \begin{tabular}{@{}l c c@{}}
    \toprule
    System & Box recall & Acc\,/\,DA \\
    \midrule
    Spotter+Anchor              & 88.5 & 79.9\,/\,71.3 \\
    \quad LayoutReader order    & 88.5 & 80.8\,/\,72.8 \\
    WordPin                     & 96.3 & 94.8\,/\,92.6 \\
    \bottomrule
  \end{tabular}
\end{table}

Table~\ref{tab:readingbank} reports the result. WordPin reaches
94.8\,/\,92.6 against 79.9\,/\,71.3 for Spotter+Anchor. LayoutReader, trained
on ReadingBank, raises Spotter+Anchor by 0.9 Acc and 1.5 DA points on its own
distribution. By the center-hit criterion of Appendix~\ref{supp:metric},
WordPin places 98.4\% of the words, so 3.6\% lie on the correct word but below
IoU~0.5.

\section{Additional Visual Results}
\label{supp:error}

\begin{figure*}[p]
  \centering
  \includegraphics[width=0.95\textwidth]{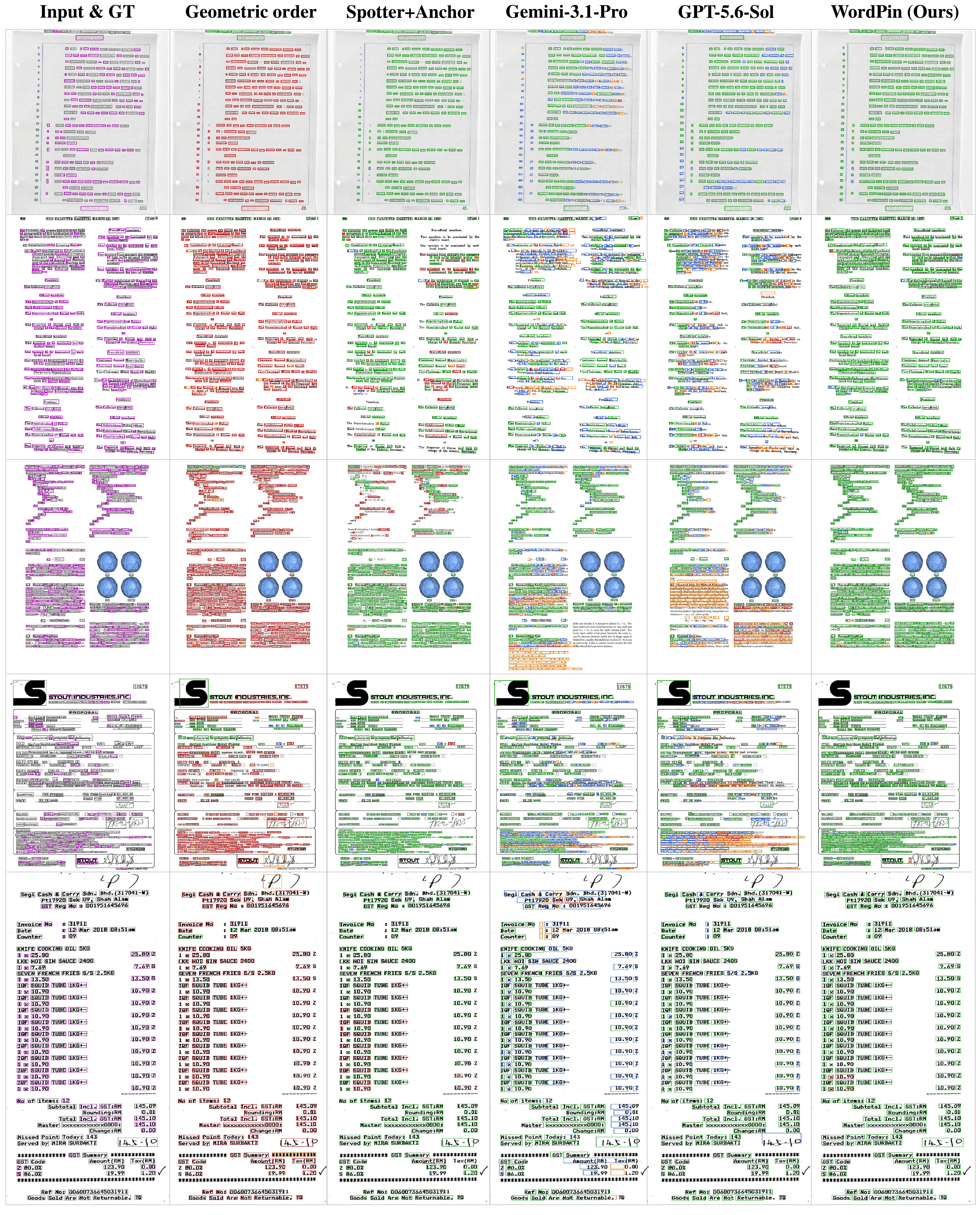}
  \caption{\textbf{Qualitative comparison on all five domains.} One page per
  domain, from top to bottom: archive, book, document, form, and receipt, with
  one column per system. In the Input \& GT
  column, \textcolor{qpurple}{\textbf{purple}} marks every word whose string
  occurs more than once on the page. In the prediction columns, a
  \textcolor{qgreen}{\textbf{green}} box is correct, a
  \textcolor{qblue}{\textbf{blue}} box lies on the correct word but is
  displaced enough to miss the IoU threshold, a
  \textcolor{qred}{\textbf{red}} box lies on a wrong word, and an
  \textcolor{qorange}{\textbf{orange}} box misses its word entirely. A word left
  blank is one the system judged absent from the page.}
  \label{fig:supp_qual}
\end{figure*}

\paragraph{Qualitative results.}
The main text compares the same systems on two pages.
Figure~\ref{fig:supp_qual} extends that comparison to one page from each of the
five domains, with the same colors.

\begin{figure*}[t]
  \centering
  \includegraphics[width=\textwidth]{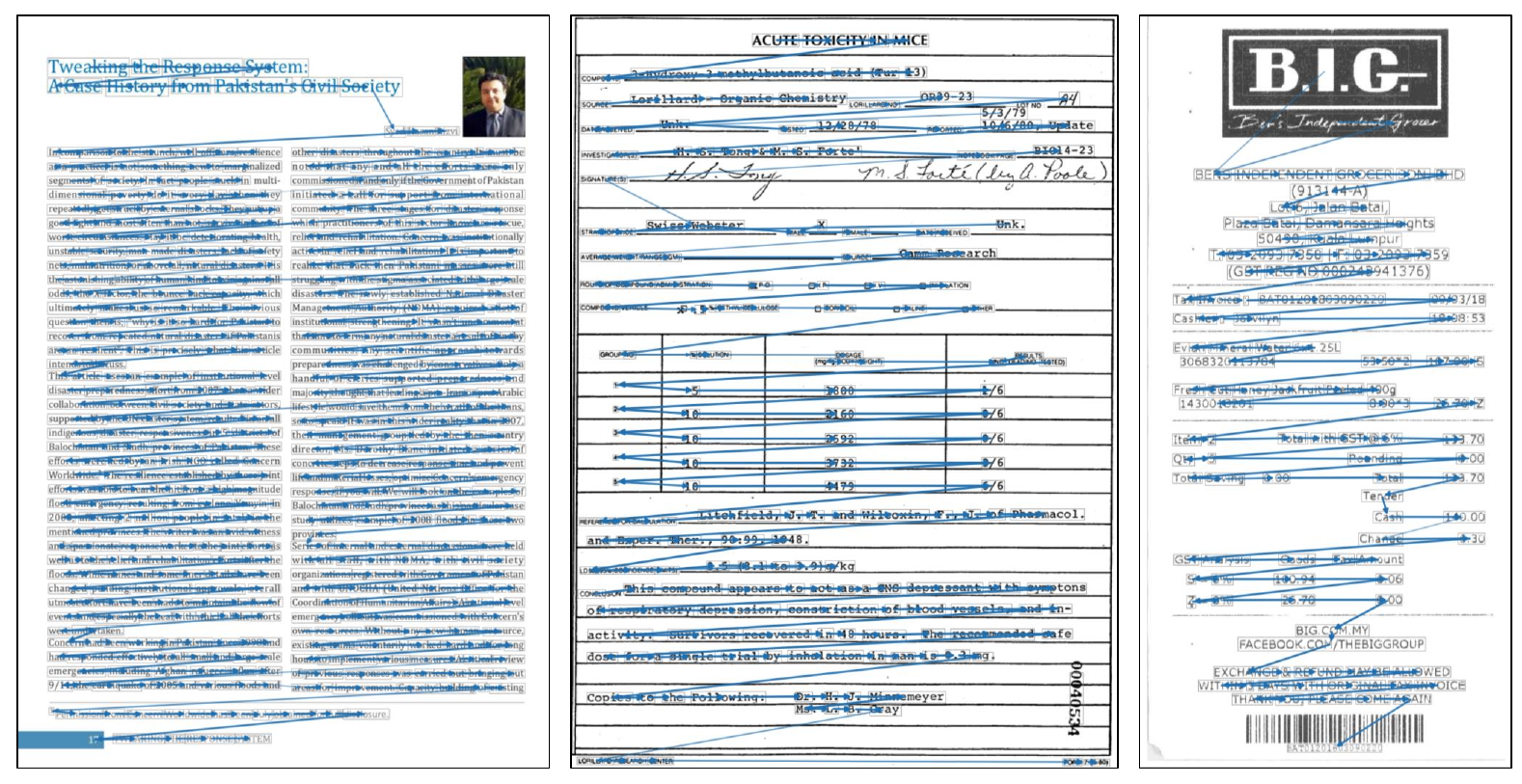}
  \caption{\textbf{The learned map on further pages.} Each box points to its
  highest-scoring successor under $M$. Left to right: a two-column article, a
  form, and a receipt. None of the three reads in the order geometry gives, yet
  the map follows the order each page is actually read in: the column break,
  the field-to-value order, and the item-to-amount pairing.}
  \label{fig:supp_paw}
\end{figure*}

\paragraph{More reading-order maps.}
Figure~\ref{fig:supp_paw} extends the main text's single page of the learned
map $M$, following each box to its highest-scoring successor on pages whose
reading order departs from the geometric one.

\end{document}